\documentclass[conference]{IEEEtran}
\IEEEoverridecommandlockouts 
\usepackage{times}
\usepackage{graphicx}

\usepackage[numbers,sort&compress]{natbib}
\usepackage{microtype}
\usepackage{amsmath,amssymb}
\usepackage{multicol}
\usepackage[table]{xcolor}
\usepackage{booktabs,tabularx}
\usepackage[bookmarks=true]{hyperref}

\begin{document}

\title{Ego2Multi: Zero-Shot Transfer from Human Egocentric Demonstrations to Multi-View Robot Manipulation}
\author{\IEEEauthorblockN{%
  Juyi Sheng\textsuperscript{1},
  Jinquan Zhang\textsuperscript{2},
  Lihao Lin,
  Yue Mo,\\
  jinglei Liang,
  Haojie Zhang,
  Dongfu Yin\textsuperscript{2},
  Mengyuan Liu\textsuperscript{1}%
}
\IEEEauthorblockA{%
  \textsuperscript{1}~Peking University\\
  \textsuperscript{2}~Shenzhen University%
}}



%

\makeatletter
\IEEEaftertitletext{%
  \noindent\begin{minipage}{\textwidth}
    \centering
    \includegraphics[width=\linewidth]{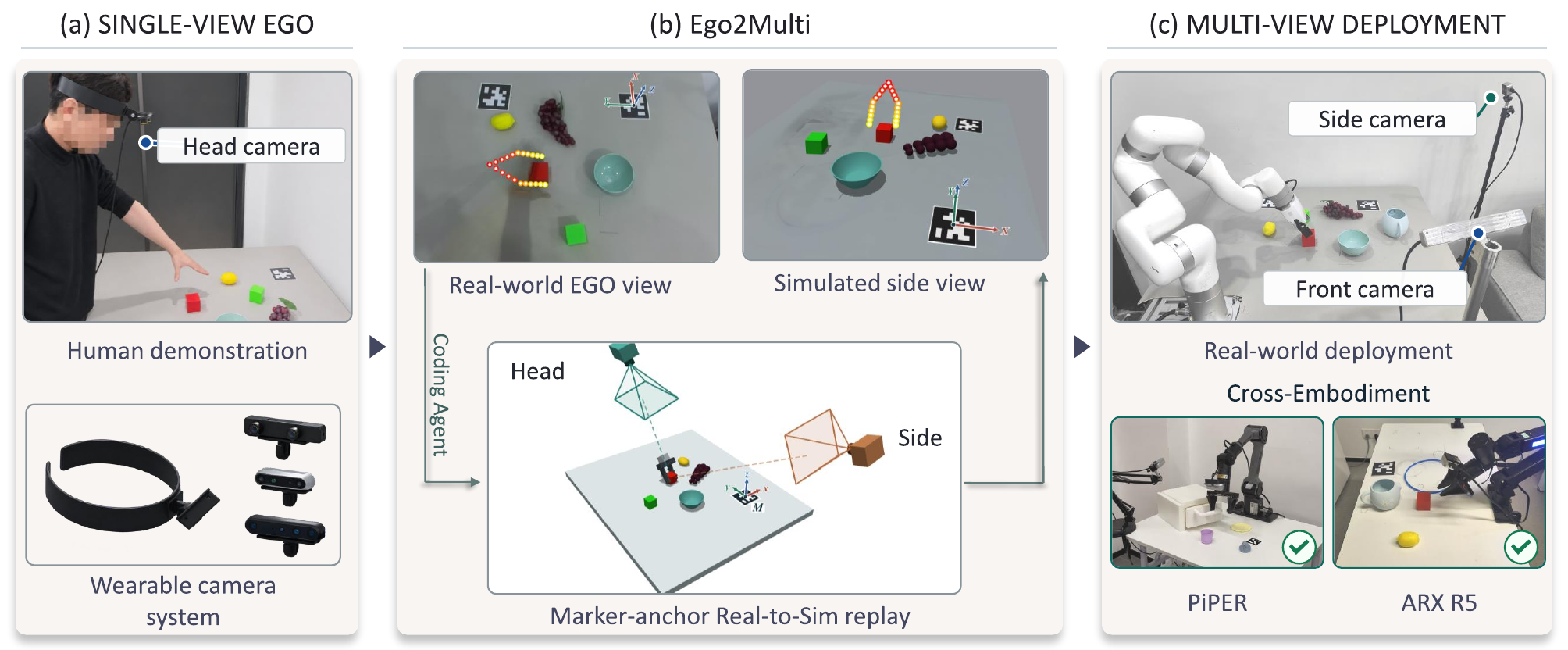}\par
    \def\@captype{figure}
\caption{\textbf{Overview of Ego2Multi.}
  (a)~A demonstrator records tasks with one head-mounted RGB-D camera in a shared marker frame $M$.
  (b)~Ego2Multi replays 3D trajectories in an agent-built MuJoCo scene to render calibrated side views and post-trains a dual-view policy with arm inpainting and a virtual gripper.
  (c)~Without robot data, one policy transfers zero-shot to fixed front and side cameras across physical robots.}
\label{fig:overview}
  \end{minipage}\par\medskip
}
\makeatother
\maketitle

\begin{abstract}
Single-camera egocentric human videos capture rich manipulation skills without robot hardware, yet policies deployed on a single static camera suffer from arm self-occlusion and depth ambiguity. Recording humans with calibrated external cameras resolves occlusion but sacrifices wearable portability. We present Ego2Multi, a robot-data-free framework that bridges single-view human capture and multi-view robot deployment via lightweight simulation replay. By anchoring 3D hand--object trajectories in a shared tabletop marker frame, Ego2Multi replays each demonstration in an agent-built MuJoCo scene to render calibrated, synchronized side views with shared action labels. Using 50 human demonstrations per task, we post-train a dual-view flow-matching policy on paired real egocentric and simulated side-view RGB using a unified virtual-gripper representation, enabling zero-shot transfer from a moving head camera to fixed front and side robot cameras. Under heavy front-view occlusion, Ego2Multi achieves a mean success rate of 76.6\% across three tasks and four simulated manipulators, exceeding the single-view baseline (8.1\%) by 68.5 percentage points. Deployed zero-shot on physical xArm and ARX~R5 robots, it achieves 76.7\% overall success and 70.8\% under physical occlusion (+56.7 percentage points over the baseline), demonstrating occlusion-robust, cross-embodiment control from human video alone. Code is available at \url{https://github.com/LogSSim/Ego2Multi}.
\end{abstract}

\IEEEpeerreviewmaketitle

\section{Introduction}
\label{sec:intro}

Robot demonstrations provide effective supervision for visuomotor manipulation, but collecting them is costly and often requires dedicated teleoperation systems~\cite{chi2023diffusion, zhao2023learning}. Egocentric human video offers a portable alternative~\cite{kareer2025egomimic}, and recent work has enabled zero-shot human-to-robot transfer from such recordings~\cite{wang2026humanego}. However, a fixed robot camera can lose sight of the gripper--object interaction as the arm reaches and grasps. Additional cameras provide complementary views, yet demonstrations recorded from a single egocentric viewpoint lack the corresponding synchronized observations. 
The challenge is to supply synchronized views with consistent action labels from human capture to robot deployment.

Recording human demonstrations with calibrated external cameras provides paired views and a common spatial reference, but ties collection to a fixed setup. Sim-and-real co-training~\cite{maddukuri2025simreal} still requires robot demonstrations, while WARPED~\cite{freeman2026warped} synthesizes only wrist-camera observations from human video. Our goal is to learn \textbf{occlusion-robust, multi-view robot policies in a shared workspace frame}, while retaining single-camera human capture and requiring no robot demonstrations.

We present \textbf{Ego2Multi} (Fig.~\ref{fig:overview}), a robot-data-free post-training framework that uses a \textbf{shared tabletop marker frame} to unify action transfer and view synthesis. Expressing hand--object states and gripper actions from head-mounted RGB-D recordings in this frame provides a common physical reference across human capture, simulation replay, and robot execution. A coding agent builds a marker-aligned MuJoCo scene from simple geometric primitives and replays each trajectory from the workstation side camera's calibrated viewpoint, pairing every rendered frame with the corresponding real egocentric observation under the same action label. Arm inpainting and a unified virtual gripper~\cite{wang2026humanego} align visual appearance across humans, robots, and simulation. We post-train a dual-view flow-matching policy on these pairs for zero-shot deployment with real front and side cameras, transforming predicted marker-frame actions into each robot's base frame for execution.

This work makes three contributions.
\begin{itemize}
    \item We introduce \textbf{Ego2Multi}, which replays single-view human
demonstrations in MuJoCo scenes built by agents to synthesize
synchronized side views, pairing them with real egocentric frames
to post-train a dual-view policy without robot data.
    \item We align human capture, simulation replay, and multi-camera robot
    execution by anchoring gripper actions and Interaction-Centric Tokens
    in a shared tabletop marker frame. 
    \item Using 50 single-view human demonstrations per task, Ego2Multi
    achieves \textbf{76.7\%} mean zero-shot success across physical robot
    embodiments (\textbf{+30.8~pp} over Single-View Marker). Under front-view
    occlusion, mean success is \textbf{76.6\%} in simulation with heavy
    occlusion (\textbf{+68.5~pp}) and \textbf{70.8\%} on physical robots
    (\textbf{+56.7~pp}).
\end{itemize}

\section{Related Work}
\label{sec:related_work}

\noindent\textbf{Human-to-Robot and Cross-Embodiment Learning.}
Human--robot co-training~\cite{kareer2025egomimic, punamiya2025egobridge} and track-guided residual policies~\cite{bharadhwaj2024track2act} require embodiment-specific robot demonstrations, while cross-embodiment foundation models~\cite{zha2026lap} and one-shot synthesis~\cite{zhou2026bidemosyn} rely on large multi-robot corpora or physical robot exemplars. Among robot-data-free methods, visual retargeting~\cite{lepert2025phantom} remains sensitive to morphology and viewpoint shifts, and 3D point abstractions~\cite{liu2025egozero} discard rich visual context. Closest to our work, HumanEgo~\cite{wang2026humanego} combines arm inpainting, virtual-gripper rendering, and Interaction-Centric Tokens (ICT) for zero-shot transfer from minutes of video. HumanEgo also explores camera-pose invariance by expressing entity poses and action trajectories relative to the first object grasped. Ego2Multi builds on ICT and uses a tabletop marker to register each demonstration to the workstation side camera, pairing recorded egocentric frames with synchronized rendered views.

\begin{figure*}[!t]
  \centering
  \includegraphics[width=\textwidth]{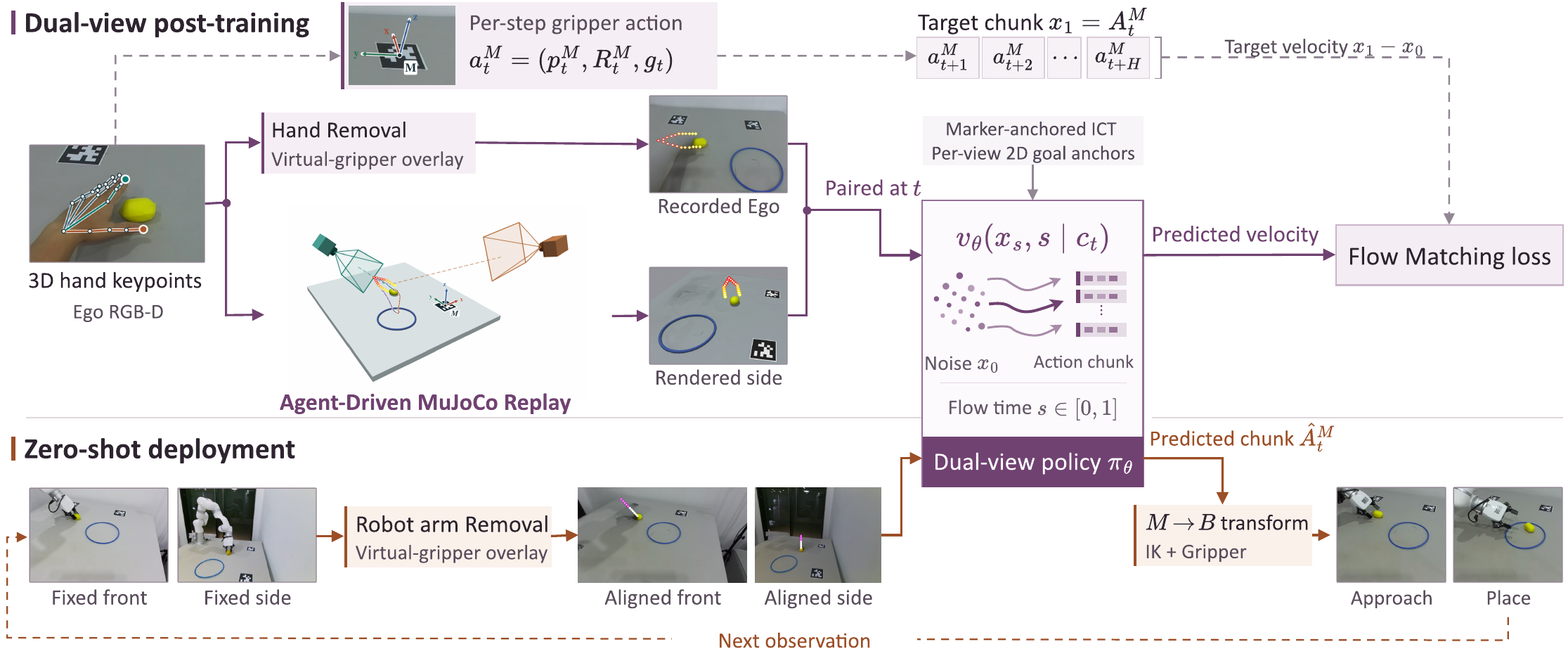}
  \caption{\textbf{Ego2Multi framework.}
    Post-training (top) pairs recorded egocentric frames and calibrated MuJoCo side views with shared ICT in marker frame $M$ to supervise flow-matching action prediction.
    Zero-shot deployment (bottom) feeds live front and side views with current ICT into $\pi_\theta$, mapping predicted poses from $M$ to robot base frame $B$.}
  \label{fig:framework}
\end{figure*}

\noindent\textbf{Multi-View Manipulation and Simulation View Completion.}
Multi-view policies~\cite{chi2023diffusion, zhao2023learning, goyal2024rvt2} resolve depth ambiguity and self-occlusion but require synchronized multi-camera robot demonstrations, while diffusion-based view augmentation~\cite{tian2024vista, chen2024roviaug} perturbs existing robot views rather than synthesizing missing external cameras. Real-to-sim pipelines~\cite{torne2024rialto, dai2024acdc, qureshi2025splatsim} and sim-and-real co-training~\cite{maddukuri2025simreal} likewise train on simulated or mixed robot trajectories. Closest in goal, WARPED~\cite{freeman2026warped} renders synthetic wrist views from human video via Gaussian Splatting, restricting deployment to eye-in-hand setups. 
Instead, Ego2Multi pairs each real egocentric frame at step $t$ with a calibrated simulated side view from a marker-aligned MuJoCo scene, enabling zero-shot cross-embodiment deployment on dual static real cameras without robot data or video generation.

\section{Method}
\label{sec:method}

\textbf{Ego2Multi} turns single-camera egocentric human videos into a multi-view robot policy in four stages (Fig.~\ref{fig:framework}): marker-frame capture (Sec.~\ref{sec:capture}), lightweight simulation replay (Sec.~\ref{sec:real2sim}), dual-view policy post-training (Sec.~\ref{sec:policy}), and zero-shot deployment (Sec.~\ref{sec:deploy}). Anchoring all 3D interactions in a shared tabletop marker frame $M$ aligns human capture, simulation replay, and multi-camera robot execution under one physical origin.

\subsection{Shared Marker-Frame Capture and Unified Visual Representation}
\label{sec:capture}

A demonstrator records each task with a head-mounted RGB-D camera over a tabletop fiducial marker defining frame $M$, where ${}^{A}T_{B} \in \mathrm{SE}(3)$ denotes the pose of frame $B$ in $A$. At each step $t$, off-the-shelf hand tracking on the aligned RGB-D frame $I_t^{\text{ego}}$ back-projects 2D keypoints with intrinsics $K_{\text{ego}}$ and lifts them into $M$ via the marker-tracked camera pose ${}^{M}T_{C_{\text{ego}},t}$. Object and goal poses ${}^{M}T_{E_k,t}$ are initialized from the first unoccluded frame and propagated rigidly with the hand after grasp onset. Retargeting the thumb--index pinch yields a 10D parallel-jaw command in $M$:
\begin{equation}
a_t^{M} = \bigl(p_t^{M},\, R_t^{M},\, g_t\bigr),
\label{eq:action}
\end{equation}
where $p_t^{M} \in \mathbb{R}^3$ and $R_t^{M} \in \mathrm{SO}(3)$ (encoded as a continuous 6D rotation~\cite{zhou2019continuity}) define the gripper pose ${}^{M}T_{\text{ee},t}$, and $g_t \in [0, 1]$ is the normalized aperture. To remove visual embodiment gaps, we segment and inpaint the hand and forearm with LaMa~\cite{suvorov2022lama}, then project the virtual-gripper wireframe of $a_t^{M}$ onto the frame to obtain $\tilde{I}_t^{\text{ego}}$~\cite{wang2026humanego}.

\subsection{Agent-Driven Real-to-Sim Multi-View Replay}
\label{sec:real2sim}

From the first unoccluded RGB-D frame, a multimodal coding agent builds a metric MuJoCo scene (MJCF) in frame $M$ using simple bounding primitives for the tabletop, objects, and goals, without custom CAD assets. We verify registration by reprojecting the head-camera trajectory onto $I_t^{\text{ego}}$. Because the virtual gripper abstracts away arm appearance and spatial tokens capture interaction geometry, coarse 3D occupancy suffices to supply cross-view parallax. We replay $\{a_t^{M}, {}^{M}T_{E_k,t}\}_{t=1}^{T}$ kinematically at each step $t$, reserving MuJoCo contact dynamics for closed-loop evaluation.

A virtual side camera configured with the workstation's calibrated intrinsics $K_{\text{side}}$ and extrinsics ${}^{M}T_{C_{\text{side}}}$ renders synchronized frames $I_t^{\text{sim-side}}$. For zero-shot transfer in both simulation and the real world, we replay trajectories with a standalone parallel-jaw gripper, hide its mesh during rendering, and directly project the wireframe of $a_t^{M}$ to obtain $\tilde{I}_t^{\text{sim-side}}$. For mixed-embodiment co-training, we instead render each robot arm mesh and apply mask inpainting before wireframe projection. Pairing real egocentric and rendered side views at each step $t$ forms the post-training dataset:

\begin{equation}
\begin{aligned}
\mathcal{D}_{\text{multi}} = \Bigl\{\bigl(&\tilde{I}_t^{\text{ego}},\, \tilde{I}_t^{\text{sim-side}},\, \mathcal{T}_t^{\text{ICT}}, \\
&\mathcal{T}_t^{\text{cam}},\, \mathcal{U}_t^{\text{goal}},\, A_t^{M}\bigr)\Bigr\}_{t},
\end{aligned}
\label{eq:dataset}
\end{equation}
where $(\tilde{I}_t^{\text{ego}}, \tilde{I}_t^{\text{sim-side}}, \mathcal{T}_t^{\text{ICT}})$ is the policy input, $A_t^{M} = (a_{t+1}^{M}, \dots, a_{t+H}^{M})$ is the shared $H$-step action chunk, and $\mathcal{T}_t^{\text{cam}}$ projects 3D goals onto per-view pixel anchors $\mathcal{U}_t^{\text{goal}}$ (Sec.~\ref{sec:policy}).

\begin{figure*}[!t]
  \centering
  \includegraphics[width=\textwidth]{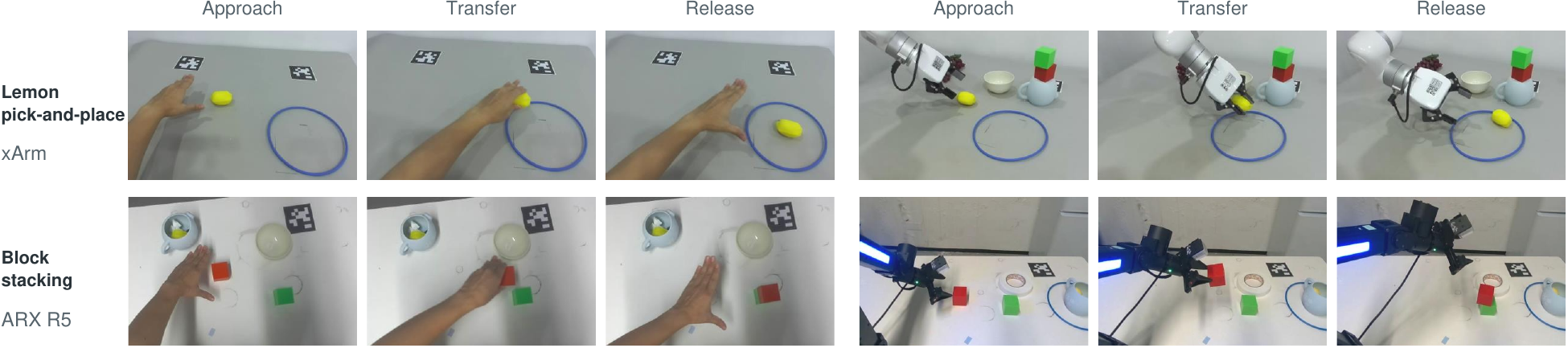}
  \caption{\textbf{Human demonstrations and zero-shot robot rollouts.}
  The left and right groups show egocentric human frames and robot execution
  frames, respectively, at approach, transfer, and release.
  The top row shows \emph{Lemon Pick-and-Place} with xArm, and the bottom
  row shows \emph{Block Stacking} with ARX~R5.}
  \label{fig:real_rollouts}
\end{figure*}

\subsection{Marker-Anchored Interaction-Centric Multi-View Policy}
\label{sec:policy}

\noindent\textbf{Marker-anchored ICT.} We encode gripper, object, and goal entities using Interaction-Centric Tokens~\cite{wang2026humanego} anchored in frame $M$. For entity $E_k$ at step $t$, our single-arm instantiation defines
\begin{equation}
\mathrm{ICT}_{k,t}^{M} = \Bigl[\underbrace{\tau_k}_{1} \;\big\|\; \underbrace{{}^{M}T_{E_k,t}}_{9} \;\big\|\; \underbrace{{}^{E_k}T_{\text{ee},t}}_{9} \;\big\|\; \underbrace{g_{k,t}}_{1}\Bigr] \in \mathbb{R}^{20},
\label{eq:marker_ict}
\end{equation}
where $\tau_k$ is the entity type, ${}^{M}T_{E_k,t}$ is its pose in $M$, ${}^{E_k}T_{\text{ee},t} = ({}^{M}T_{E_k,t})^{-1} {}^{M}T_{\text{ee},t}$ is the relative gripper pose, and $g_{k,t}$ is the gripper aperture (or a sentinel for non-gripper entities). Each 9D pose concatenates normalized 3D translation and 6D rotation~\cite{zhou2019continuity}; multi-arm setups extend by appending one relative pose block per arm. Both views share $\mathcal{T}_t^{\text{ICT}} = \{\mathrm{ICT}_{k,t}^{M}\}_{k=1}^{N}$.

\noindent\textbf{Per-view goal attention.} Given intrinsics $K_v$ and camera pose ${}^{M}T_{C_v,t} = ({}^{M}R_{C_v,t}, {}^{M}p_{C_v,t})$ for view $v \in \{\text{ego/front}, \text{side}\}$, we project the shared 3D goal $p_{\text{goal}}^{M} \in \mathbb{R}^3$ to pixel coordinates:
\begin{equation}
u_{\text{goal}}^{v} = \Pi\Bigl(K_v \, {}^{M}R_{C_v,t}^{\top}\bigl(p_{\text{goal}}^{M} - {}^{M}p_{C_v,t}\bigr)\Bigr),
\label{eq:goal_proj}
\end{equation}
where $\Pi(\cdot)$ is perspective division. A Gaussian spatial bias $w_v(p_x, p_y) = \exp\bigl(-\|(p_x, p_y) - u_{\text{goal}}^{v}\|_2^2 / (2\sigma_v^2)\bigr)$ with learnable width $\sigma_v$ modulates each view's image cross-attention logits~\cite{wang2026humanego}.

\noindent\textbf{Dual-view flow matching.} We initialize $\pi_\theta$ from a single-view marker-anchored policy $\pi_{\theta_0}$ pre-trained on $\tilde{I}_t^{\text{ego}}$ with standard visual augmentations (photometric jitter and random cutout). A shared visual backbone encodes $(\tilde{I}_t^{\text{ego}}, \tilde{I}_t^{\text{sim-side}})$ into patch tokens, which are concatenated with $\mathcal{T}_t^{\text{ICT}}$ as context $c_t$. For $s \sim \mathcal{U}(0, 1)$, we interpolate between noise $x_0 \sim \mathcal{N}(0, I)$ and $x_1 = A_t^{M}$ via $x_s = (1 - s)x_0 + s x_1$, training a transformer decoder cross-attending to $c_t$ to predict velocity $v_\theta(x_s, s \mid c_t)$:
\begin{equation}
\mathcal{L}_{\text{FM}}(\theta) = \mathbb{E}_{s, x_0, x_1} \Bigl[ w_p \|\Delta p\|_2^2 + w_r \|\Delta r\|_2^2 + w_g \|\Delta g\|_2^2 \Bigr],
\label{eq:fm_loss}
\end{equation}
where $\Delta(\cdot) = v_\theta(x_s, s \mid c_t) - (x_1 - x_0)$ decomposes into position, 6D rotation, and aperture velocity errors~\cite{lipman2023flow}. We include dense auxiliary objectives~\cite{wang2026humanego}; during dual-view post-training, we additionally apply photometric jitter to $\tilde{I}_t^{\text{sim-side}}$ to bridge real--sim gaps, and retain random cutout alongside view dropout on $\tilde{I}_t^{\text{ego}}$ to prevent over-reliance on the primary view.

\subsection{Zero-Shot Multi-View and Cross-Embodiment Deployment}
\label{sec:deploy}

At deployment, $\pi_\theta$ runs with frozen weights on calibrated front and side cameras $\mathcal{T}_t^{\text{cam}} = \{{}^{M}T_{C_{\text{front}}}, {}^{M}T_{C_{\text{side}}}\}$ given the marker-to-base transform ${}^{B}T_{M} \in \mathrm{SE}(3)$. Object and goal poses are initialized from the first unoccluded RGB-D frame. Each planning cycle maps the end-effector pose from forward kinematics into $M$ via ${}^{M}T_{\text{ee},t} = ({}^{B}T_{M})^{-1} {}^{B}T_{\text{ee},t}$ and, with measured aperture $g_t$, overlays the virtual gripper onto both arm-inpainted views to form $(\tilde{I}_t^{\text{front}}, \tilde{I}_t^{\text{side}})$.

Fixed-step Euler integration of $\pi_\theta$ produces $\hat{A}_t^{M} = (\hat{a}_{t+1}^{M}, \dots, \hat{a}_{t+H}^{M})$. After Gram--Schmidt orthogonalization of predicted rotations onto $\mathrm{SO}(3)$, we transform each target pose ${}^{M}\hat{T}_{t+h} = (\hat{p}_{t+h}^{M}, \hat{R}_{t+h}^{M})$ to the robot base frame $B$ via
\begin{equation}
{}^{B}\hat{T}_{t+h} = {}^{B}T_{M} \, {}^{M}\hat{T}_{t+h},
\label{eq:base_transform}
\end{equation}
and execute the chunk via inverse kinematics (IK) with gripper commands $\hat{g}_{t+h}$. After each chunk, we estimate each object's full 6D pose in $M$ from available RGB-D views that show it, even partially. Otherwise, we mask its token in $\mathcal{T}_t^{\text{ICT}}$ for that update. Transferring the frozen policy to another parallel-jaw arm requires updating only ${}^{B}T_{M}$, the arm mask, and the IK solver.

\begin{figure}[!t]
  \centering
  \includegraphics[width=0.96\columnwidth]{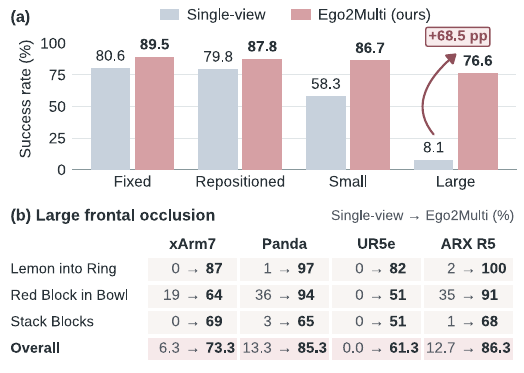}
  \caption{\textbf{Zero-shot multi-embodiment simulation (gripper-only training).} (a) Mean success rate by test condition. (b) Success rates by task and robot under heavy front-view occlusion.}
  \label{fig:sim_results}
\end{figure}

\section{Experiments}
\label{sec:experiments}

We test three hypotheses in simulation and on physical robot workstations.
\begin{itemize}
    \item \textbf{H1 (Zero-shot hybrid-view transfer).}
    A policy post-trained on paired real egocentric and simulated side-view
    RGB can perform the demonstrated tasks zero-shot using static real front
    and side cameras.
    \item \textbf{H2 (Occlusion robustness from lightweight replay).}
    With calibrated side views rendered from geometric primitives, the
    dual-view policy achieves higher success than Single-View Marker under
    heavy front-view occlusion in simulation and on physical robots.
    \item \textbf{H3 (Marker-anchored cross-embodiment control).}
    A policy that expresses entity poses and end-effector targets in the
    shared tabletop marker frame achieves comparable success under nominal
    and relocated marker placements and transfers across parallel-jaw arms
    with frozen weights via robot-specific inverse kinematics.
\end{itemize}

\begin{figure*}[!t]
  \centering
  \includegraphics[width=0.95\textwidth]{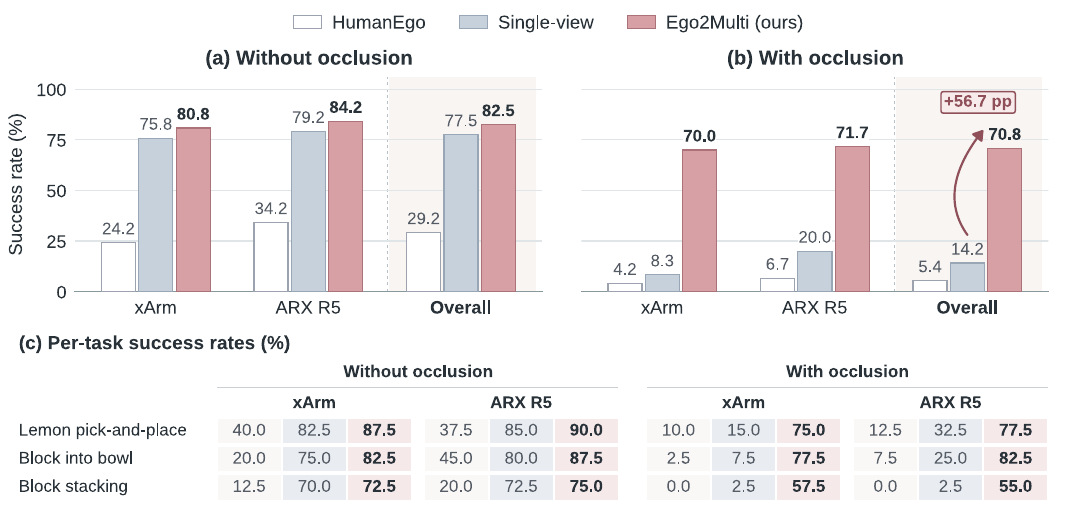}
  \caption{\textbf{Zero-shot transfer to physical xArm and ARX~R5 robots.} Mean success rates (a) without and (b) with front-view occlusion. (c) Success rates by task and robot in both conditions.}
  \label{fig:real_results}
\end{figure*}

\subsection{Experimental Setup}
\label{sec:exp_setup}

\noindent\textbf{Tasks and baselines.}
We evaluate on three tabletop tasks---\emph{Lemon Pick-and-Place} (lemon into ring), \emph{Block Placement in a Bowl} (red block into bowl), and \emph{Block Stacking}. For each method, we train one policy per task using 50 single-view human demonstrations. Both single-view baselines update object poses from the front camera alone. \textbf{Ego2Multi} also uses the side camera. \textbf{Single-View Marker} ($\pi_{\theta_0}$) expresses ICT in $M$, and \textbf{HumanEgo}~\cite{wang2026humanego} uses an episode-specific camera frame ($\text{REF}$). All methods use the same perception frontend and single-view augmentations (with view dropout applied only during dual-view post-training). The quantitative plots report closed-loop success rates (\%) and use \emph{Single-view} for Single-View Marker and \emph{Multi-view} for Ego2Multi. Within each condition, we average success rates across the three tasks for each robot, then across robots.

\noindent\textbf{Simulation protocol.}
We test four simulated manipulators (xArm7, Franka Panda, UR5e, and ARX~R5) under MuJoCo contact dynamics across two training regimes: (i)~\emph{zero-shot gripper-only transfer} and (ii)~\emph{mixed-embodiment co-training}, where the 50 demonstrations are replayed on each manipulator to yield 50 IK-validated trajectories per arm (200 per task). At evaluation, every arm renders its own body with mask inpainting and virtual-gripper projection. We run 100 closed-loop rollouts per task, robot, and condition across four settings: unobstructed front views with nominal (\emph{Fixed}) and relocated (\emph{Repositioned}) markers, plus partial (\emph{Small}) and heavy (\emph{Large}) front-view occlusion.

\noindent\textbf{Real-world protocol.}
We deploy frozen Ego2Multi policies on physical xArm and ARX~R5 workstations with calibrated static front and side cameras. We run 40 closed-loop trials per task, robot, and method in two conditions (clear or physically occluded front view), for 480 trials per method (Fig.~\ref{fig:real_results}).

Figure~\ref{fig:real_rollouts} shows two examples of the frozen policies
reproducing the demonstrated object placements. The xArm releases the lemon
inside the ring, and the ARX~R5 places the red block on the green block.

\subsection{Simulation Evaluation}
\label{sec:exp_sim}

\begin{figure}[t]
  \centering
  \includegraphics[width=0.92\columnwidth]{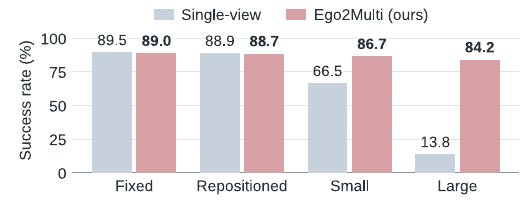}
  \caption{\textbf{Mixed-embodiment co-training in simulation.}
  Mean success rates across three tasks and four manipulators
  under each test condition.}
  \label{fig:sim_mixed}
\end{figure}

\noindent\textbf{Occlusion and relocation robustness (H2, H3).}
Under gripper-only training (Fig.~\ref{fig:sim_results}a),
Ego2Multi outperforms Single-View Marker in all four conditions.
On unobstructed views, mean success increases from
80.6\% to 89.5\% on \emph{Fixed} and
79.8\% to 87.8\% on \emph{Repositioned}.
Ego2Multi thus maintains high success after marker relocation,
with a decrease of 1.7~pp from \emph{Fixed},
supporting consistent execution across the tested marker placements.
The advantage over Single-View Marker grows with front-view
occlusion: +28.4~pp on \emph{Small}
(58.3\%$\rightarrow$86.7\%) and
\textbf{+68.5~pp} on \emph{Large}
(8.1\%$\rightarrow$\textbf{76.6\%}),
showing that primitive-based simulated side views suffice
to sustain manipulation under severe front occlusion.

\noindent\textbf{Zero-shot cross-embodiment transfer (H3).}
We train one policy per task using a standalone gripper
without robot arm meshes, then evaluate the same frozen policy
on all four manipulators (Fig.~\ref{fig:sim_results}b).
Under \emph{Large} occlusion, Ego2Multi outperforms
Single-View Marker on all 12 task--robot pairs,
raising mean success on xArm7
(6.3\%$\rightarrow$73.3\%),
Franka Panda (13.3\%$\rightarrow$85.3\%),
UR5e (0.0\%$\rightarrow$61.3\%), and
ARX~R5 (12.7\%$\rightarrow$86.3\%).
Each arm executes the policy's marker-frame gripper targets
through its own IK solver, enabling transfer without
embodiment-specific policy training.

\noindent\textbf{Mixed-embodiment co-training (H2).}
We additionally replay the same 50 human demonstrations
on each of the four manipulators, yielding
200 embodiment-specific trajectories per task for joint training
(Fig.~\ref{fig:sim_mixed}).
Ego2Multi and Single-View Marker perform comparably on
unobstructed views
(\emph{Fixed}: 89.0\% vs.\ 89.5\%;
\emph{Repositioned}: 88.7\% vs.\ 88.9\%).
Under occlusion, Ego2Multi leads by +20.2~pp on
\emph{Small} (86.7\% vs.\ 66.5\%) and
\textbf{+70.4~pp} on \emph{Large}
(\textbf{84.2\%} vs.\ 13.8\%).
Its \emph{Large}-occlusion success is 7.6~pp above
the gripper-only result.
The dual-view advantage therefore persists when both methods
are trained on replays from all four evaluated embodiments.

\subsection{Cross-Embodiment Real-World Evaluation}
\label{sec:exp_real}

We deploy frozen per-task policies on physical xArm
and ARX~R5 workstations with calibrated static front and side
cameras (Fig.~\ref{fig:real_results}).
Each policy is trained solely on 50 human demonstrations
paired with arm-free MuJoCo side views.
Deployment uses each robot's marker-to-base transform
${}^{B}T_{M}$, arm mask, and IK solver.
We run 40 trials per task, robot, and condition,
for 480 trials per method.

\noindent\textbf{Zero-shot hybrid-view transfer (H1, H3).}
Across all 480 trials, Ego2Multi achieves
\textbf{76.7\%} overall success (368/480),
exceeding Single-View Marker (45.8\%, +30.8~pp)
and HumanEgo (17.3\%, +59.4~pp).
Success reaches \textbf{75.4\%} on xArm and
\textbf{77.9\%} on ARX~R5 with the same frozen
per-task policy weights.
These results demonstrate transfer from paired real egocentric
and simulated side views to dual real static cameras,
together with cross-embodiment execution on both physical arms,
without robot demonstrations or policy fine-tuning.

\noindent\textbf{Marker-frame alignment improves
single-view transfer (H3).}
With the oblique front view unobstructed
(Fig.~\ref{fig:real_results}a),
Single-View Marker achieves 77.5\% mean success,
compared with 29.2\% for the camera-frame HumanEgo baseline
(+48.3~pp).
This gain supports expressing both global entity poses
and end-effector actions in a shared tabletop frame
for transfer from human capture to fixed-camera execution.
Ego2Multi further increases success to \textbf{82.5\%}
(80.8\% on xArm and 84.2\% on ARX~R5),
providing an additional 5.0~pp gain with dual-view feedback.

\noindent\textbf{Physical occlusion robustness (H2, H1).}
Under physical front-view occlusion
(Fig.~\ref{fig:real_results}b,c),
success falls to 5.4\% for HumanEgo and
14.2\% for Single-View Marker.
Ego2Multi maintains \textbf{70.8\%} mean success
(\textbf{+56.7~pp} over Single-View Marker),
reaching 70.0\% on xArm and 71.7\% on ARX~R5.
It improves all six task--robot pairs, notably lifting
\emph{Block Stacking} from 2.5\% with Single-View Marker
on both arms to 57.5\% on xArm and 55.0\% on ARX~R5.
The policy trained with primitive-based side renderings
thus remains effective with real dual-camera feedback
under physical occlusion.
\section{Conclusion}
\label{sec:conclusion}

We presented \textbf{Ego2Multi}, a framework that learns dual-view
manipulation policies without robot demonstrations. It pairs single-camera
egocentric human videos with calibrated side views rendered by marker-aligned
MuJoCo replay, enabling zero-shot deployment with fixed front and side cameras.
Compared with Single-View Marker, Ego2Multi improves the success rate by
\textbf{68.5 percentage points} under heavy front-view occlusion across four
simulated manipulators and by \textbf{56.7 percentage points} under physical
front-view occlusion on xArm and ARX~R5.
Beyond this scope, future work could explore marker-free scene registration
to handle tabletop marker occlusion and reduce reliance on explicit calibration
of camera extrinsics, particularly for the static side camera.

\bibliographystyle{plainnat}
\bibliography{references}

\end{document}